%% file: main.tex
\PassOptionsToPackage{table}{xcolor}
\documentclass[twocolumn]{galbot}

\usepackage{amsmath,amssymb}
\usepackage{url}

\input{preamble}

\title{\method: Towards Human-Like Whole-Body Intelligence}

\author[1,3,*]{Xuchuan Chen}
\author[1,3,*]{Zekun Qi}
\author[2,3,*]{Yintianrun Zhang}
\author[1,3]{Ruixi Yu}
\author[2,3]{Dairu Liu}
\author[2,3]{Luyang Niu}
\author[2,3]{Yuxuan Wan}
\author[2,3]{Weiheng Liu}
\author[1,3]{Zekai Li}
\author[3]{Chenghuai Lin}
\author[1,3]{Yingsheng Zhang}
\author[1,3]{Zhuo Cao}
\author[2,3,\dagger]{He Wang}
\author[1,3,\dagger]{Li Yi}
\affiliation[1]{Tsinghua University}
\affiliation[2]{Peking University}
\affiliation[3]{Galbot}
\contribution[*]{Equal contribution}
\contribution[\dagger]{Corresponding authors}

\date{December 29, 2026\hspace{1.2em}{\sffamily\bfseries Project Page:}
  \href{https://galaxygeneralrobotics.github.io/anthrovla/}{galaxygeneralrobotics.github.io/anthrovla}}

\input{sec/0_abstract}

\begin{document}
\maketitle
\input{fig/teaser}
\input{sec/1_intro}
\input{sec/2_related}
\input{sec/3_method}
\input{sec/4_experiments}
\input{sec/5_conclusion}

\bibliographystyle{ieeenat_fullname}
\bibliography{main}

\input{sec/X_suppl}

\end{document}

%% file: preamble.tex
\usepackage{cuted} %< for strip environment

\usepackage{currfile} %< for \currfilebase macro

\usepackage{caption} %< for "\captionof" commands (teaser)
\renewcommand{\paragraph}[1]{\vspace{.5em}\noindent\textbf{#1.}}

\usepackage{multirow}
\usepackage{algorithm}
\usepackage{algpseudocode}
\usepackage{enumitem}
\newtheorem{proposition}{Proposition}
\newcommand{\NUM}[1]{\if\relax\detokenize{#1}\relax\textcolor{red}{?}\else#1\fi}  %< experimental number; an empty one shows as a red ?
\usepackage{colortbl}
\definecolor{themeteal}{HTML}{3E9488}
\definecolor{oursbg}{HTML}{DDEFEB}
\definecolor{groupbg}{HTML}{EFF1F4}
\newcommand{\oursrow}{\rowcolor{oursbg}}
\newcommand{\grouprow}{\rowcolor{groupbg}}
\newcolumntype{O}{>{\columncolor{oursbg}}c}
\newcommand{\method}{AnthroVLA}
\newcommand{\artc}{A-RTC}
\newcommand{\SOne}{S1}
\newcommand{\SZero}{S0}

%% file: sec/0_abstract.tex
\abstract{
Humanoid loco-manipulation systems have steadily improved in task success, yet on real robots their motion often
remains jerky, pauses between action chunks, and deviates from the planned trajectory during locomotion. Humans, in contrast, show whole-body intelligence (WBI): spatially,
they coordinate the whole body to accomplish a task, and temporally, they move smoothly and continuously. We present \method{}, a humanoid loco-manipulation system aimed at human-like WBI. Since a task constrains the body only
through hand--object contact and foot placement, its high-level policy, System~1 (\SOne{}), predicts only the poses of
the wrists and ankles and is pretrained on about \NUM{50,000} hours of egocentric human video. Its whole-body tracker, System~0 (\SZero{}), is trained once on over \NUM{4,000} hours of human motion and
generates human-like motion for the rest of the body. Because a walking robot predicts each action chunk in a body
frame that keeps moving while the chunk is executed and continued, anchored real-time chunking (\artc{}) executes each
chunk in the frame in which it was predicted and transitions to the next without pausing. We show that this requires localization to be consistent between training and
deployment, not accurate, so that leg odometry suffices. On a Unitree G1, \method{} completes four loco-manipulation tasks, learned from \NUM{200} robot and \NUM{1,000} human demonstrations each,
with a mean success rate of \NUM{82.5\%} and chains all four in one episode. Its motion is smoother than human teleoperation of the same robot, and
\artc{} transitions between chunks as smoothly as within them, whereas common execution schemes jump about ten times more in
simulation.
}

%% file: fig/teaser.tex
% Fig. 1. Generated by fig/src/gen_teaser.py: centre = Blender (Cycles) render in fig/src/render/
% (render_teaser_blender.py, vitruvian_pose.py); (1) egocentric frames + hand labels from ego_overlay.py;
% (5) stroboscopic composites of three runs by strobe.py, thumbnails by extract_frames.py (crops exclude people).
\begin{figure*}[t]
\centering
\includegraphics[width=\linewidth]{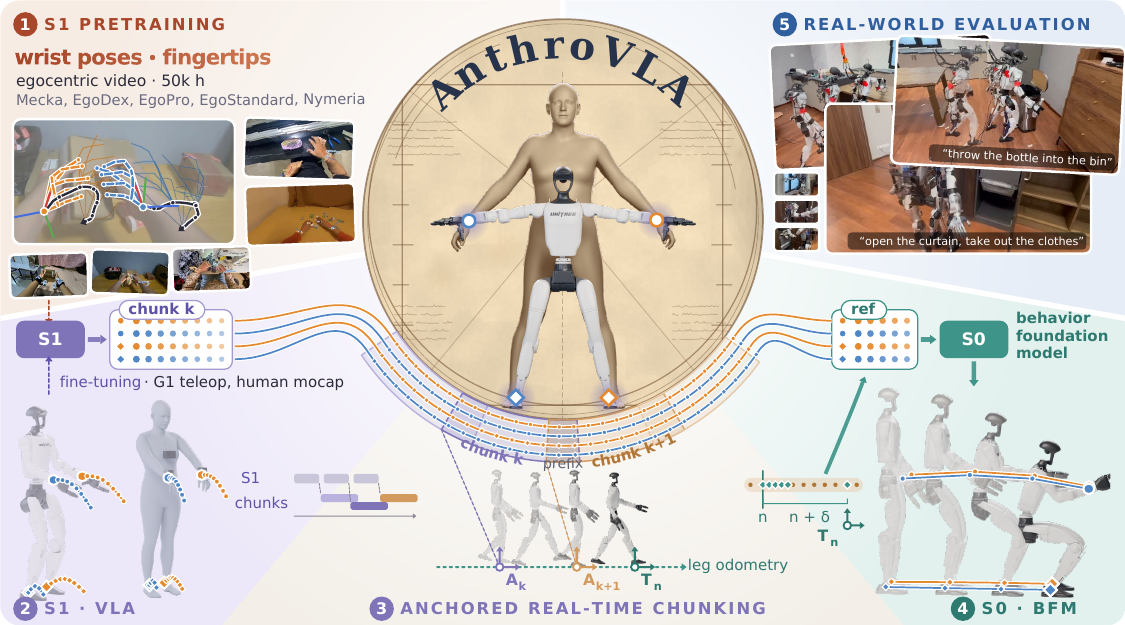}
\caption{\textbf{\method{} produces human-like whole-body loco-manipulation by learning only where the body
interacts with the world.} The policy, pretrained on egocentric human video, predicts only wrist and
ankle poses, while a tracker trained on human motion moves the whole body. \artc{} executes each chunk in the frame in which it was predicted, keeping the motion continuous while walking.}
\label{fig:teaser}
\end{figure*}

%% file: sec/1_intro.tex
\section{Introduction}
\label{sec:intro}

A central goal for humanoid robots is whole-body intelligence (WBI), the ability to coordinate the entire body to navigate the environment, interact with objects, and maintain balance, often at the same time. Unlike a fixed-base robot arm, which can pause or correct an awkward movement without losing stability, a humanoid must move with care. Abrupt motions, poorly coordinated limbs, or discontinuous trajectories can destabilize the robot before it completes the task. For humanoids, therefore, motion quality matters not only for appearance or efficiency but also for reliable task execution.

Recent humanoid loco-manipulation systems typically adopt a hierarchical architecture, where a high-level policy, System~1 (\SOne{}), commands a whole-body controller, System~0 (\SZero{})~\cite{helix02,psi0}. \SOne{} is often a vision-language-action model (VLA)~\cite{groot_n1,psi0,lambda0,openhlm} or a world action model~\cite{motionwam,latentforesight,wbwam}, trained to predict joint targets or motion-tracker latents. Despite improvements in task success, real-robot motions often remain jerky, interrupted between action chunks, and inconsistent during locomotion. Designing such a system for human-like WBI raises two questions, which correspond to its spatial and temporal aspects: what the high-level policy should predict, and how its action chunks should be executed while the body moves. For the first, we observe that a task specifies where the hands should interact with objects and where the feet should step, but rarely determines how every joint should move. Indeed, humans can accomplish the same reach with similar hand trajectories but different joint configurations~\cite{bernstein1967,morasso1981,flash1985}.

This observation motivates the principle that \emph{the high-level policy should decide where the body interacts with the world, while the low-level controller decides how the body moves.} As Fig.~\ref{fig:teaser} shows, \method{} is a humanoid loco-manipulation system built around this separation. Its \SOne{}, the brain, predicts only the poses of both wrists and ankles, together with hand commands. Its \SZero{}, the cerebellum, translates these sparse targets into coordinated, human-like whole-body motion. Trained once with reinforcement learning on over \NUM{4,000} hours of human motion, \SZero{} provides a reusable motion prior without task-specific retraining. Rather than learning every joint trajectory, \SOne{} focuses on the actions that matter for the task, while \SZero{} handles the remaining degrees of freedom.

This separation also simplifies the use of human data, since task-level actions require only end-effector poses rather than full-body motion labels or retargeting. We therefore pretrain \SOne{} on about \NUM{50,000} hours of egocentric human video, using hand poses as actions, without whole-body retargeting. During fine-tuning on robot and human demonstrations, it additionally learns the ankle targets needed for locomotion. In this way, egocentric video teaches the policy how humans interact with objects, while the motion prior in \SZero{} teaches the robot how to coordinate its body. The two sources of human data are thus complementary.

The second question concerns prediction while moving, namely \emph{how a robot can follow a continuous plan when the frame in which it predicts keeps moving}. A VLA typically predicts actions in chunks, and real-time chunking~\cite{rtc} allows the next chunk to be generated while the current one executes. For a fixed-base arm, consecutive chunks share a reference frame. A robot that moves while it predicts, such as a walking humanoid, predicts each chunk relative to its body at one instant, executes it with a body that has since moved, and continues it with a chunk predicted relative to yet another pose, so naively executing or stitching the chunks can shift targets, introduce discontinuities, or cause the robot to miss its destination. This problem does not depend on what the policy outputs. Joint, velocity and latent commands are also predicted relative to the body at one instant, but since they do not name a place in the world, the mismatch stays implicit and is left to a low-level controller that does not see the task. End-effector targets make it explicit, and thereby solvable. To address it, we propose anchored real-time chunking (\artc{}). Each chunk remains anchored to the body frame in which it was predicted, while consecutive chunks are connected through a committed prefix re-expressed in the frame of the new chunk. This allows the robot to plan while moving and transition between chunks without stopping. Moreover, by using the same lightweight leg odometry for training labels and deployment, \artc{} requires consistent rather than globally accurate localization, eliminating the need for SLAM or external tracking.

We evaluate \method{} on a real Unitree G1 across four loco-manipulation tasks and their combination, using \NUM{200} robot and \NUM{1,000} human demonstrations per task. It achieves an average success rate of \NUM{82.5\%}, compared with \NUM{47.5\%} without egocentric pretraining, while producing smoother motion than human teleoperation of the same robot. In closed-loop simulation, \artc{} makes transitions between action chunks as smooth as the motion within them, whereas conventional execution schemes introduce roughly ten times larger discontinuities. Consistency also matters more than accuracy: in simulated replay, an odometry that is off by at least \NUM{40\%} but shared by labels and deployment stops the robot \NUM{97}\,mm from the demonstrator, whereas an accurate one that differs from the labels misses by \NUM{267}\,mm. Human-like WBI thus arises from the combination of task-focused planning, a human-motion prior, and continuous execution.

Our contributions are threefold:
\begin{itemize}[nosep]
    \item We introduce \method{}, which separates task-level end-effector planning from whole-body motor coordination in humanoid loco-manipulation, enabling human-like WBI with a reusable controller and scalable egocentric pretraining.
    \item We propose \artc{}, which makes chunk transitions as smooth as the motion within chunks on a robot that predicts while it moves, and show that it needs consistent, not accurate, localization.
    \item We demonstrate reliable loco-manipulation on a real Unitree G1, achieving \NUM{82.5\%} average success with smoother motion than human teleoperation.
\end{itemize}

%% file: sec/2_related.tex
\section{Related work}
\label{sec:related}

\subsection{Humanoid loco-manipulation}
Most humanoid loco-manipulation systems stack a high-level policy on top of a general whole-body tracker. Trackers
learned with reinforcement learning on human motion~\cite{omnih2o,hover,gmt,beyondmimic,sonic,humanoidgpt,bfm,scalebfm,bfmzero,limmt}
follow commands ranging from full-body references to a few keypoints, and several are trained with masked or sparse
command modes~\cite{hover,bfm,scalebfm}. Human-aligned benchmarks evaluate them~\cite{humantracker,switchjustdance}, and
similar policies learn athletic and perceptive skills~\cite{latent,cat}. Our \SZero{} is such a tracker, driven by wrists and ankles.

High-level policies differ in what they command. Humanoid VLAs command joints, arm joints with base
velocity~\cite{groot_n1,psi0}, or the latent command of a specific tracker~\cite{lambda0,openhlm,zerohlm,huge}.
Humanoid world action models~\cite{motionwam,latentforesight,wbwam}, which condition actions on a video model, and
policies built on a motion generator~\cite{kimodo} use the same kinds of commands. The concurrent
ALV~\cite{alv} builds the motion prior into the high-level policy, which learns to generate whole-body motion first from
language and then from vision, whereas \method{} keeps this prior in \SZero{}, so that \SOne{} predicts only end-effector
targets. Complementary to the choice of commands, ScaleVLA~\cite{scalevla} scales the vision-language backbone of VLAs to 552
billion parameters. Policies that output sparse
task-space targets, such as end-effector poses, instead leave whole-body control to the tracker. UMI-on-Legs~\cite{umi_on_legs} passes
end-effector trajectories to a quadruped controller, and HuMI~\cite{humi}, BifrostUMI~\cite{bifrostumi},
HALOMI~\cite{halomi}, Workhorse~\cite{workhorse}, CEER~\cite{ceer} and HiWET~\cite{hiwet} extend such targets to humanoids. How
sparse the targets can be is still an open design question: SP-HLM~\cite{sphlm} inserts a motion generator before the
tracker, and OpenHLM~\cite{openhlm} finds a three-point interface inferior to a whole-body joint-space interface.
\method{} uses four end-effector targets, the wrists and the ankles, since the task is defined where the body
interacts with the world, and executes them with an executor designed for a moving body. It
combines this interface with a language-conditioned VLA pretrained on egocentric video, and its \SZero{} needs neither
task-specific training nor a motion generator.

\subsection{Learning from human data}
Robot policies learn from human data collected through teleoperation~\cite{humanplus,omnih2o,twist2}, robot-free capture
rigs~\cite{umi,humi,bifrostumi,workhorse}, and egocentric datasets used for
pretraining~\cite{egoscale,egohumanoid,egohumanoid_v2,lambda0,egovla,ironmind,huge,koda,zerowbc}, usually after retargeting to robot
joints or encoding into a tracker latent. Any2Act~\cite{any2act} translates human videos and other demonstrations into the camera layout and
action space of the executing robot for in-context learning. $\lambda_0$~\cite{lambda0}, closest to our \SOne{}, pretrains on egocentric hand data and then
mid-trains on whole-body human capture so that its VLA learns whole-body motion. In \method{}, \SOne{} instead
learns only what is measured at the end effectors, the hands in egocentric video and the
wrists and ankles in motion capture, without retargeting, while \SZero{}, trained on human motion, generates
human-like motion for the rest of the body~\cite{humanoidgpt}.

\subsection{Action chunking and real-time execution}
Action chunking~\cite{act,diffusion_policy} makes motion temporally consistent, but slow inference causes pauses or jumps
between chunks. Real-time chunking (RTC)~\cite{rtc} predicts the next chunk while the current one executes and
inpaints the actions that are certain to be executed. Training-time RTC conditions the policy on this prefix
during training~\cite{rtc_training}, and other work compensates for inference latency by conditioning on the predicted
future state~\cite{vlash,futurertc}, by faster sampling~\cite{faster}, or by correcting~\cite{a2c2} or natively continuing chunks~\cite{legato,discretertc}. However, these methods do not explicitly
handle a prediction frame that moves between chunks. On a robot that moves while it predicts, such as a walking humanoid, each
chunk is predicted in a different body frame, whatever the policy outputs, yet humanoid systems adopt these methods
with little change, for joint and velocity commands~\cite{psi0,dash}, latent commands~\cite{zerohlm}, or references spliced with a fixed overlap~\cite{vlk}. Workhorse~\cite{workhorse} does
account for the moving frame. It predicts each chunk in the torso frame of its observation, re-expresses it in the
current torso frame, and trains both models to tolerate the remaining drift. Our anchored real-time chunking
(\artc{}) instead measures the drift with the same odometry in training and deployment, so neither model has to tolerate it.

%% file: sec/3_method.tex
\section{\method{}}
\label{sec:method}

\input{fig/pipeline}

\method{} is based on the principle that a task is defined only where the body interacts with the world. \SOne{} therefore
predicts only end-effector targets, and \SZero{} moves the whole body to reach them (Fig.~\ref{fig:pipeline}).

% ---------------------------------------------------------------------------------------------------------------
\subsection{Interface: where body meets world}
\label{sec:interface}

A loco-manipulation task constrains the body only through hand--object contact and foot placement. The interface
between the two layers therefore consists of the poses of four end effectors $\mathcal{E}$, the two wrists and the two ankles.
\SOne{} predicts only these poses, whereas \SZero{} resolves the remaining kinematic redundancy~\cite{bernstein1967} with
human-like motion. This interface is \emph{measurable on humans}, since egocentric video records the wrist poses and motion
capture records all four, so human data require no retargeting. It is also \emph{task-agnostic}, so \SZero{} is trained only once.

\paragraph{Action representation}
Let $n$ index control steps, spaced $\Delta t=20$\,ms apart, $T_n\in SE(3)$ be the pelvis pose in the odometry frame $\mathcal{W}$,
and $\nu(T)$ be the body frame of a pose $T$, a gravity-aligned frame located at the ground projection of $T$ with
the heading of $T$, in which heights are measured from the ground. \SOne{} predicts chunks $a_{0:H}$ of $H=20$ keyframes
spaced $s=3$ control steps apart, which span $1.2$\,s. Predicting sparse keyframes instead of a target at every control step
yields a smoother trajectory, and since the keyframes are interpolated linearly, \SZero{} still receives a target at every control step.
A chunk whose first keyframe is at control step $n_0$ is expressed in its
\emph{anchor} $A=\nu(T_{n_0})$, the body frame at that control step. Each keyframe is
\begin{equation}
  a=\bigl(\{X_e\}_{e\in\mathcal{E}},\;h,\;\sigma\bigr),
  \label{eq:action}
\end{equation}
where $X_e\in SE(3)$ is the pose of end effector $e$, with rotations in the continuous 6-D
representation~\cite{zhou2019continuity}, $h$ are the hand commands, and $\sigma\in SE(2)$ is the planar pelvis pose relative to the anchor.
\SZero{} tracks only $\{X_e\}$, whereas $\sigma$ is never executed and is used at deployment only in the prefix of \artc{}. We write $K_e(q)$ for the pose of $e$ relative to the pelvis at joints $q$, and
$F\cdot a$ for $a$ mapped from $F$ to $\mathcal{W}$.

% ---------------------------------------------------------------------------------------------------------------
\subsection{S1: end-effector targets learned from human and robot data}
\label{sec:s1}

Following the principle, \SOne{} needs supervision only on the end effectors. It is therefore pretrained on egocentric human video,
which measures the hands, and fine-tuned on robot teleoperation and human motion capture, which measure all four end
effectors. In both stages, the actions follow Eq.~\eqref{eq:action}.

\paragraph{Policy}
\SOne{} is conditioned on the head and wrist camera images $I_n$, the language instruction $\ell$, and a state history
$Z_n$, the measured end-effector poses and hand states at the last four keyframe times. Each state is expressed in the
body frame $\nu(T_n)$ of its own control step, so the history requires no re-projection at deployment. The policy
consists of a vision-language backbone initialized from Qwen3.5-2B~\cite{qwen35}, which encodes $I_n$ and $\ell$, and a flow-matching
diffusion-transformer action head with the architecture of GR00T N1.7~\cite{groot_n1}, conditioned on the backbone
features and on $Z_n$. The action head is initialized randomly, so that, before fine-tuning, its action prior comes entirely from
egocentric pretraining. \SOne{} is trained with flow matching, and keyframes without supervision, including the
prefix keyframes of \artc{}, are masked from the loss.

\paragraph{Pretraining}
Pretraining uses about \NUM{50,000} hours of egocentric human video, with the hand components of
Eq.~\eqref{eq:action} as actions, expressed in the yaw-only frame of the head camera, the human counterpart of
$\nu(T_n)$. Human data that record the feet, such as Nymeria~\cite{nymeria}, are used for their hands only, because in most human datasets the feet are estimated from video and are too inaccurate to serve as action labels, and the few that
capture them make up a small share of the hours. The ankle targets are learned during fine-tuning from data that measure them directly.

\paragraph{Fine-tuning}
Fine-tuning uses G1 teleoperation and human motion capture, both expressed in the action space of
Eq.~\eqref{eq:action}, and the ankle poses and $\sigma$ are learned only at this stage. For the robot data, $T_n$ is
obtained from the same leg odometry that runs at deployment, as \artc{} requires, and a chunk starting at control step $n_0$ is
labeled in its anchor $A=\nu(T_{n_0})$ as
\begin{equation}
  \begin{aligned}
    X_{e,i}&=A^{-1}\,T_{n_0+is}\,K_e(q_{n_0+is}),\\
    \sigma_i&=A^{-1}\,\nu(T_{n_0+is}),\qquad i=0,\dots,H-1.
  \end{aligned}
  \label{eq:labels}
\end{equation}
For the human data, motion capture tracks the four end effectors. Since the trackers on the human body are not located
at the end-effector frames of the robot, each trajectory is mapped into the same action space by a rigid transform,
calibrated once per end effector so that the grasp points of the human and robot hands coincide. Tracking the result with \SZero{} gives the pelvis trajectory, $\sigma$ and the anchors.

% ---------------------------------------------------------------------------------------------------------------
\input{fig/mechanism}
\subsection{S0: a sparse-keypoint motion tracker}
\label{sec:s0}

\SZero{} is a behavior foundation model~\cite{bfm}, a general motion tracker driven by sparse keypoints, which, given target poses for a few body parts, moves the
whole body to reach them with human-like motion while keeping the robot balanced. Following ScaleBFM~\cite{scalebfm}, a single policy is trained with several sparse command modes, with the reward terms of
Humanoid-GPT~\cite{humanoidgpt}. It is trained once, on over \NUM{4,000} hours of human motion retargeted to the G1,
and never sees task data. At
deployment, it runs in the mode that tracks the four end effectors $\mathcal{E}$. At every control step, it receives
their targets $X^\star_{n+\delta}$ at a few future control steps. From these and proprioception, it outputs PD joint targets $q^\star_n$.
As App.~\ref{sec:exp-s0} shows, it tracks more accurately than the released checkpoint of ScaleBFM on its
official test sets and on held-out G1 data.

\paragraph{Wrist compensation}
\SZero{} tracks the wrist targets only approximately, which can be insufficient for precise grasping. Part of the
tracking error is a steady-state bias that depends on the arm configuration and therefore varies slowly along the
trajectory, so that it can be compensated by integral feedback. We therefore apply a task-space proportional-integral
controller to the error of each wrist, map its output to the arm joints, and add it to their PD targets, leaving the
output of \SZero{} unchanged. In closed-loop simulation, this compensation reduces the mean wrist position error from
\NUM{40} to \NUM{21}\,mm and the mean orientation error from \NUM{5.3}$^\circ$ to \NUM{3.0}$^\circ$, without affecting
the feet.

% ---------------------------------------------------------------------------------------------------------------
\subsection{Anchored real-time chunking}
\label{sec:artc}

Humans plan while they move, and a new plan continues the ongoing movement~\cite{flash1991}. Likewise, a chunked
policy should keep executing during inference, and each new chunk should continue the previous one. Real-time
chunking~\cite{rtc} achieves this on a fixed base, where all chunks share one frame. Any robot that moves while it
predicts breaks this assumption, whatever its actions are, as Fig.~\ref{fig:mechanism} illustrates for a walking
humanoid. Chunk $k$ is predicted from the observation at control step $n_k$ and
expressed in its anchor $A_k=\nu(T_{n_k})$, but it is executed while the body walks and is continued by chunk $k{+}1$,
which is expressed in another frame $A_{k+1}$. To execute the chunks faithfully, the executor must therefore know at
every control step where the body is relative to $A_k$, and at a transition how $A_{k+1}$ relates to $A_k$.

Existing humanoid systems either leave this problem implicit or tolerate it. Systems that command joints and base
velocity~\cite{groot_n1,psi0} or a motion latent~\cite{openhlm,zerohlm} also predict relative to the body, but their
commands do not name a place in the world. Real-time chunking is then applied as on a fixed base, only to compensate
for the inference latency, and the motion of the body during a chunk, including where the feet land, is left to a
controller that does not see the task. Systems with explicit targets make the problem visible and handle the
mismatch between plan and body in other ways: Workhorse trains the planner on randomly drifted histories and retrains
the tracker for each task under drifting commands~\cite{workhorse}, and SP-HLM inserts a motion generator before the
tracker~\cite{sphlm}. \artc{} addresses the problem with a simple execution scheme that needs no globally accurate
localization. It rests on two ideas: the
localization only needs to be consistent between training and deployment, and consecutive chunks can be made to agree.

\paragraph{Localization}
To keep deployment lightweight, we use no SLAM or other external localization and localize the pelvis with a
stance-foot leg odometry that uses only the IMU and the joint encoders. The yaw is taken from the IMU, the height
from the stance ankle, and the horizontal position from the kinematic chain to the stance foot, which is assumed to be
fixed. The error of this odometry accumulates over a long walk but remains small over one chunk of about two steps;
its median in simulation is \NUM{0.5\%} of the distance.

\paragraph{Consistency instead of accuracy}
The remaining drift is harmless as long as it is the same in training and deployment, and \artc{} ensures this in two
ways. First, the training labels and the deployment use the same, \emph{shared odometry}. Second, every keyframe of
chunk $k$ is decoded in its \emph{fixed anchor} $A_k$ until the chunk is replaced; equivalently, each chunk is mapped
once into $\mathcal{W}$ with the pose at its observation. The targets then depend only on the pose of the body
relative to $A_k$, so the drift accumulated before the chunk cancels, and only the drift within the chunk remains,
which the same odometry produces in training and deployment, as Proposition~\ref{prop:consistency} in App.~\ref{sec:supp-artc} shows. The localization therefore needs to be consistent, not globally accurate. Conversely,
deploying with an estimator other than the one that produced the labels breaks the cancellation even if it is more
accurate, as Sec.~\ref{sec:exp-consistency} confirms. Two natural alternatives break it as well, because they do not
keep the anchor fixed. Decoding in the current body frame counts the motion of the body twice, so the targets move
with the body and the robot does not come to rest. Re-aligning an arriving chunk to the latest pose appears to correct
drift, but it makes the chunk inconsistent with its observation.

\paragraph{Continuity}
To make consecutive chunks agree, \artc{} follows real-time chunking~\cite{rtc,rtc_training} and extends it to moving
frames. Chunk $k{+}1$ starts with a \emph{committed prefix}, the $P$ keyframes of chunk $k$ about to run, re-expressed
in its own anchor,
\begin{equation}
  \tilde a^{k+1}_i=\bigl(A_{k+1}^{-1}A_k\bigr)\cdot a^k_{i_0+i},\qquad i=0,\dots,P-1,
  \label{eq:prefix}
\end{equation}
where $i_0$ is the keyframe that chunk $k$ has reached when chunk $k{+}1$ is observed. Since inference takes up to $d$
keyframes, chunk $k{+}1$ takes over $d$ keyframes after its observation, and in a \emph{synchronized transition} it
replaces chunk $k$ at the point that chunk $k$ has then reached. The robot thus never waits for inference, and since
consecutive chunks agree over the prefix, a transition looks like any other keyframe.

On the robot, a chunk arrives about \NUM{140}\,ms after its observation, within $d=3$ keyframes; we use $P=5$, and each
chunk executes for about $0.8$\,s. Together, shared odometry, fixed anchors, the committed prefix and the synchronized
transition keep execution continuous using only the IMU and joint encoders of the robot. Sec.~\ref{sec:exp-exec} removes
each of them in closed-loop simulation and finds the predicted failures, for the synchronized transition once chunks arrive late.

%% file: fig/pipeline.tex
% Fig. 2. Generated by fig/src/gen_pipeline.py.
\begin{figure*}[t]
\centering
\includegraphics[width=\linewidth]{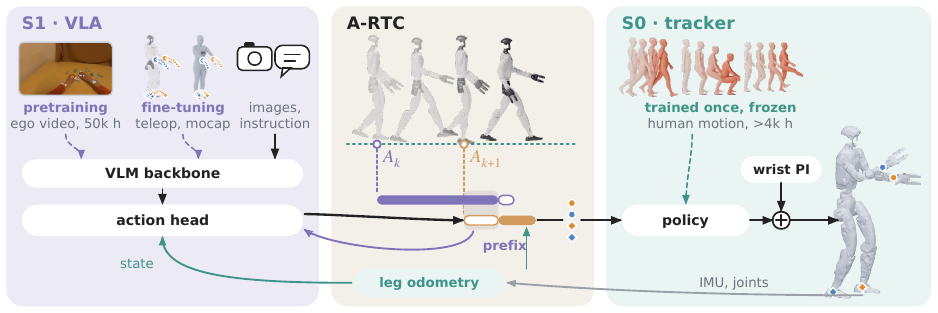}
\caption{\textbf{Overview of \method{}.} \SOne{} predicts a chunk of end-effector targets from the images, the
instruction and the state. \artc{} executes each chunk in the body frame in which it was predicted, its anchor, and
passes the targets of the wrists and ankles to \SZero{}, whose policy moves the whole body while a
proportional-integral term corrects each wrist. The leg odometry, which reads only the IMU and the joint encoders,
provides the body pose and the state. \SOne{} is pretrained on egocentric human video and fine-tuned on teleoperation and
motion capture, whereas \SZero{} is trained once on human motion and then frozen. Dashed lines denote training data.}
\label{fig:pipeline}
\end{figure*}

%% file: fig/mechanism.tex
% Fig. 3. Generated by fig/src/gen_figs.py.
\begin{figure*}[t]
\centering
\includegraphics[width=\linewidth]{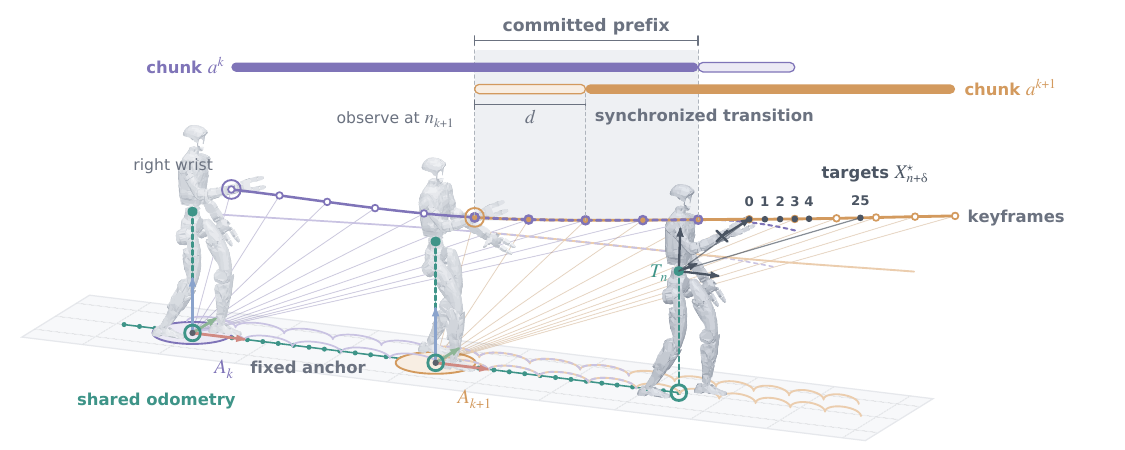}
\caption{\textbf{Anchored real-time chunking.} Chunk $k$, in purple, is expressed in the anchor $A_k$, the body
frame at its observation, and is decoded in this fixed anchor until it is replaced, while the body pose $T_n$ comes
from the same leg odometry as in training. While chunk $k$ runs, chunk $k{+}1$, in orange, is predicted from a later observation, starting with the
committed prefix, the keyframes of chunk $k$ about to run re-expressed in $A_{k+1}$. It arrives $d$ keyframes later
and takes over at the point that chunk $k$ has reached. Dark dots: targets
$X^\star_{n+\delta}$, $\delta\in\{0,1,2,3,4,25\}$, sent to \SZero{}.}
\label{fig:mechanism}
\end{figure*}

%% file: sec/4_experiments.tex
\section{Experiments}
\label{sec:exp}

\begin{figure*}[t]
\centering
\includegraphics[width=\linewidth]{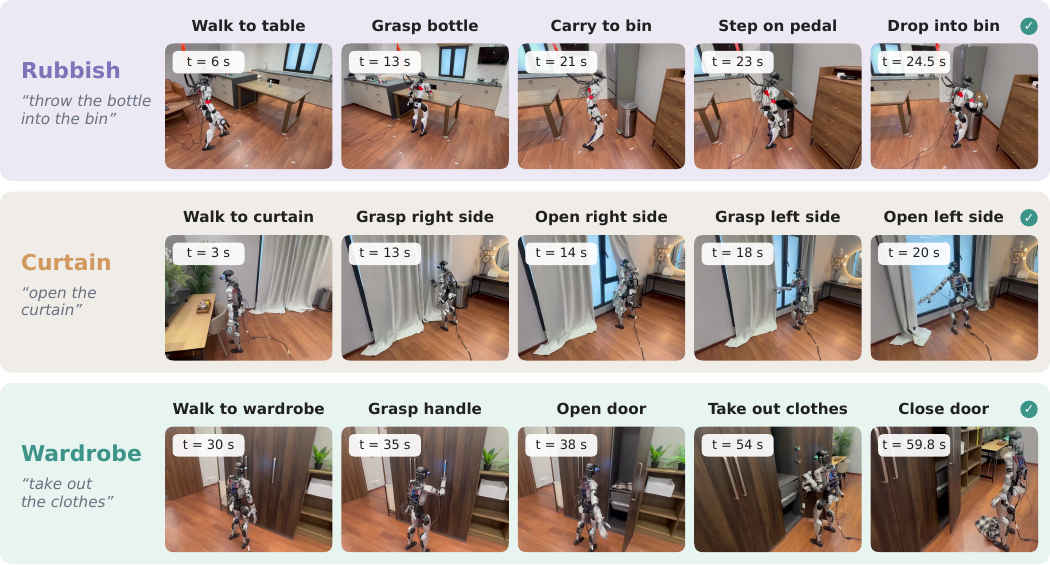}
\caption{\textbf{\method{} on a real Unitree G1.} Key stages of three tasks, each starting with a walk to the object.
Rubbish: the robot grasps the bottle, steps on the pedal to open the bin and drops the bottle in. Curtain: it opens the
right side, then the left. Wardrobe: it grasps the handle, opens the door, takes out the clothes and closes the door.}
\label{fig:real}
\end{figure*}

We address four questions.
\begin{itemize}[nosep,align=left,labelindent=0pt,labelwidth=1.6em,labelsep=0.4em,leftmargin=2em]
  \item[\textbf{Q1}] Does \method{} complete real loco-manipulation tasks reliably?
  \item[\textbf{Q2}] Does egocentric human video help \SOne{}?
  \item[\textbf{Q3}] Does \artc{} transition between chunks smoothly while the robot walks, and does it need accurate
        localization?
  \item[\textbf{Q4}] Does \method{} move like a human, and what does the end-effector interface contribute?
\end{itemize}

% ---------------------------------------------------------------------------------------------------------------
\subsection{Setup}
\label{sec:exp-setup}

\paragraph{Hardware}
We use a Unitree G1 (29 DoF) with BrainCo Revo2 hands, an OAK-D Pro W camera on the head and an OAK-1 W on each
wrist. Images are rectified to $1280\times800$, with a horizontal field of view of about $97^\circ$, and resized to
$358\times224$. \SOne{} and \SZero{} run on an off-board RTX 5090 workstation.

\paragraph{Data and training}
\SOne{} is pretrained on five egocentric datasets, Mecka~\cite{mecka}, EgoStandard~\cite{egostandard},
EgoPro~\cite{egopro}, EgoDex~\cite{egodex} and Nymeria~\cite{nymeria}, and fine-tuned on G1 teleoperation and human
motion capture; see App.~\ref{sec:supp-s1}.

\paragraph{Tasks}
Each task starts with a walk to the object, and a trial succeeds when all sub-goals are reached in order. In
\emph{Rubbish}, the robot lifts a bottle off a table, carries it to a pedal bin, and steps on the
pedal to open the lid and drops it in. In \emph{Curtain}, it grasps the curtain and pulls it open. In
\emph{Wardrobe}, it opens the door, grasps the clothes and takes them out. In \emph{Chair}, it grasps a
chair and pulls it out from the table. Rubbish and Wardrobe have three sub-goals each,
Curtain and Chair two. \emph{Chain} combines all four tasks, ten sub-goals in total, in one episode.

\paragraph{Protocol}
Each method runs \NUM{20} real trials per task. Object and start positions vary within $\pm20$\,cm along one
randomized list shared by all methods, and the methods are interleaved in blocks so that battery and floor wear favor
none. The operator judges success; a fall counts as a failure, and there is no time limit.

\paragraph{Simulation}
Executors and odometries are compared in closed-loop MuJoCo simulation with the same \SZero{}, where the walk can be
measured exactly. On each of \NUM{65} held-out demonstrations, the robot starts from the demonstration's first state,
the policy sees the recorded images at the robot's current progress, and chunks arrive with the delays measured on the
robot. Replaying the demonstrations themselves as plans, instead of running \SOne{}, isolates the executor. This
setting scores where the robot stops; the digital twin of App.~\ref{sec:exp-ego-sim}, a model of the room with the task objects, additionally scores the stages of the tasks.

\paragraph{Metrics}
The \emph{stop error} is the distance between the final stances of the robot and the demonstrator, and the
\emph{odometry error} is the signed error of the walked distance relative to the truth. The \emph{transition jump} is
the second difference of the commanded wrist and ankle positions when a new chunk takes over; we report its 95th percentile in mm and its ratio to all other control steps, so that a ratio near~1 means a smooth transition. \emph{Pauses}
counts, per minute, the intervals of at least 0.2\,s in which the wrist speed stays below 20\% of its median over
4\,s. For \emph{smoothness}, following the minimum-jerk model~\cite{flash1985}, we report the RMS \emph{joint jerk} of
the arms, the \emph{wrist jerk} relative to the pelvis and, to compare robots with humans, the SPARC~\cite{sparc} and
LDLJ~\cite{ldlj} of the wrist speed.

% ---------------------------------------------------------------------------------------------------------------
\subsection{Task success (Q1)}
\label{sec:exp-main}

\begin{table}[t]
\centering
\small
\caption{Real-robot success rate, \NUM{20} trials per task. All policies share the fine-tuning of Sec.~\ref{sec:exp-human} and run with \artc{} and \SZero{}. Chain: all four tasks in one episode.}
\label{tab:main}
\setlength{\tabcolsep}{3pt}
\resizebox{\linewidth}{!}{%
\begin{tabular}{lcccccc}
\toprule
Method & Rubbish & Curtain & Wardrobe & Chair & Mean & Chain \\
\midrule
GR00T N1.7~\cite{groot_n1} & 70\% & 85\% & 60\% & 75\% & 72.5\% & 10\% \\
Qwen3.5, random head & 35\% & 80\% & 20\% & 55\% & 47.5\% & 0\% \\
\oursrow \method{} (ours) & \textbf{75\%} & \textbf{90\%} & \textbf{70\%} & \textbf{95\%} & \textbf{82.5\%} & \textbf{40\%} \\
\bottomrule
\end{tabular}}
\end{table}

Fig.~\ref{fig:real} shows three of the tasks on the robot. As Table~\ref{tab:main} shows, \method{} succeeds in
\NUM{70}--\NUM{95\%} of the trials of each task and in \NUM{82.5\%} on average. It completes the chain of ten
sub-goals in \NUM{8} of \NUM{20} trials, close to the \NUM{45\%} expected if the four tasks failed independently, so
chaining adds almost no failure. GR00T N1.7, in contrast, completes the chain in \NUM{10\%} of the trials, below the \NUM{27\%} expected.

% ---------------------------------------------------------------------------------------------------------------
\subsection{Egocentric pretraining (Q2)}
\label{sec:exp-human}

The three policies of Table~\ref{tab:main} share the fine-tuning data of Sec.~\ref{sec:s1}, the training steps and the
normalization, and differ in what precedes fine-tuning. GR00T N1.7~\cite{groot_n1} has its own
vision-language backbone, is pretrained on robot data and about \NUM{20,000} hours of egocentric human video, and shares
the action-head architecture of \SOne{}. The second policy is the Qwen3.5 backbone of \SOne{} with a
randomly initialized action head, and \method{} adds egocentric pretraining to it, so the last two isolate its effect.

Egocentric pretraining raises the mean success rate from \NUM{47.5\%} to \NUM{82.5\%}, above the \NUM{72.5\%} of GR00T N1.7, and only \method{} completes the chain regularly, in \NUM{40\%} of the trials against \NUM{0\%} and \NUM{10\%}. We
attribute this gain to the wrist targets, which egocentric video demonstrates on many everyday objects. The digital
twin supports this. There, we fine-tune \SOne{} twice on the same \NUM{886} robot demonstrations, with and without egocentric
pretraining, so that only the initialization differs. Without it, the policy touches the bottle in \NUM{26} of \NUM{34}
episodes but never lifts it, and it never opens the wardrobe door or the curtain. With it, the policy lifts the bottle in \NUM{18}
episodes, carries it to the bin in \NUM{16} and drops it in \NUM{4}, and opens the curtain in \NUM{4} of \NUM{24}.
App.~\ref{sec:exp-ego-sim} describes the setup.

% ---------------------------------------------------------------------------------------------------------------
\subsection{Chunk transitions while walking (Q3)}
\label{sec:exp-exec}

While the robot walks, each new chunk must take over from the running one without a jump. We compare \artc{} with
three common executors in closed-loop simulation and run \artc{} on the real robot.
\begin{itemize}[nosep]
  \item \emph{Synchronous}: finish a chunk, then stop and wait for the next, the common default.
  \item \emph{Asynchronous}: predict the next chunk during execution and switch to it on arrival.
  \item \emph{Re-anchored RTC}~\cite{rtc}: real-time chunking, which starts the new chunk with the motion about to run but at the robot's current pose.
\end{itemize}

\begin{table}[t]
\centering
\small
\caption{Chunk transitions while walking, same checkpoint. Top: simulation, \NUM{65} held-out demonstrations. Bottom: real
robot, \NUM{196} development runs of the four tasks. Anch.: chunk placed at the pose of its image; Prefix: chunk starts with the motion about to run. Medians; pauses averaged.}
\label{tab:exec}
\setlength{\tabcolsep}{3pt}
\resizebox{\linewidth}{!}{%
\begin{tabular}{lccccccc}
\toprule
 & & & Pauses & \multicolumn{2}{c}{Transition} & Joint jerk & SPARC \\
\cmidrule(lr){5-6}
Execution & Anch. & Prefix & (/min) $\downarrow$ & p95 (mm) $\downarrow$ & ratio $\downarrow$ & (rad/s$^3$) $\downarrow$ & $\uparrow$ \\
\midrule
\grouprow \multicolumn{8}{l}{\emph{Simulation, closed loop}} \\
Synchronous & \checkmark & -- & \NUM{2.1} & \NUM{123} & \NUM{10.8} & \NUM{197} & \NUM{-2.85} \\
Asynchronous & \checkmark & -- & \NUM{1.3} & \NUM{116} & \NUM{11.1} & \NUM{222} & \NUM{-2.66} \\
Re-anchored RTC & -- & \checkmark & \NUM{2.4} & \NUM{105} & \NUM{9.7} & \NUM{174} & \NUM{-2.55} \\
\oursrow \artc{} (ours) & \checkmark & \checkmark & \NUM{1.6} & \textbf{\NUM{10.6}} & \textbf{\NUM{0.96}} & \textbf{\NUM{81}} & \textbf{\NUM{-2.48}} \\
\midrule
\grouprow \multicolumn{8}{l}{\emph{Real robot, closed loop}} \\
\oursrow \artc{} (ours) & \checkmark & \checkmark & \NUM{1.5} & \NUM{9.2} & \NUM{0.92} & \NUM{373} & \NUM{-2.75} \\
\bottomrule
\end{tabular}}
\end{table}

As Table~\ref{tab:exec} shows, only \artc{} transitions without a jump. Its transitions are as smooth as the rest of the motion,
with a ratio of \NUM{0.96} in simulation and \NUM{0.92} on the real robot, whereas every other executor jumps about ten
times more at a transition than within a chunk, with ratios of \NUM{9.7}--\NUM{11.1}. These jumps raise the joint jerk of the
whole motion from \NUM{81} to \NUM{174}--\NUM{222}\,rad/s$^3$. As App.~\ref{sec:exp-delay} shows, a slower
policy does not bring the jumps back as long as the committed prefix covers its delay, up to \NUM{300}\,ms with $P=6$.

\paragraph{Effect on task success}
The jumps also cost success. Table~\ref{tab:exec-task} runs \SOne{} in the digital twin with the task objects and changes only the
executor. These policies are fine-tuned on an earlier, smaller data collection (App.~\ref{sec:exp-ego-sim}), so the
table compares methods and does not predict real-robot rates. With \artc{}, \SOne{} lifts the bottle in \NUM{49} of \NUM{102}
episodes, against \NUM{18}--\NUM{30} with the other executors, and most often in each of the three runs (App.~\ref{sec:exp-exec-task}). A jump at a transition
moves the hand just as it closes on the bottle or carries it, and a synchronous executor stops the body before each
new chunk, so the grasp is missed or the bottle slips. At the wardrobe, the two executors with a committed prefix open the door most often, and
\artc{} takes the clothes out most often.

\begin{table}[t]
\centering
\small
\caption{Task success in the digital twin, from the start poses of the real deployments. Episodes reaching each stage,
summed over three runs; the joint command was run once. \method{} uses \artc{} and the wrists + ankles interface; each
other row changes one of the two.}
\label{tab:exec-task}
\setlength{\tabcolsep}{3pt}
\resizebox{\linewidth}{!}{%
\begin{tabular}{lccccc}
\toprule
 & \multicolumn{3}{c}{Rubbish} & \multicolumn{2}{c}{Wardrobe} \\
\cmidrule(lr){2-4}\cmidrule(lr){5-6}
 & Lifted & Carried & In bin & Door open & Taken out \\
\midrule
\oursrow \method{} (ours) & \textbf{\NUM{49/102}} & \textbf{\NUM{48/102}} & \textbf{\NUM{8/102}} & \NUM{45/69} & \textbf{\NUM{5/69}} \\
\midrule
\grouprow \multicolumn{6}{l}{\emph{Other executors}} \\
Synchronous & \NUM{18/102} & \NUM{18/102} & \NUM{0/102} & \NUM{39/69} & \NUM{0/69} \\
Asynchronous & \NUM{27/102} & \NUM{24/102} & \NUM{0/102} & \NUM{26/69} & \NUM{0/69} \\
Re-anchored RTC & \NUM{30/102} & \NUM{30/102} & \NUM{7/102} & \textbf{\NUM{48/69}} & \NUM{3/69} \\
\midrule
\grouprow \multicolumn{6}{l}{\emph{Other interfaces}} \\
Joint command (IK) & \NUM{0/34} & \NUM{0/34} & \NUM{0/34} & \NUM{0/23} & \NUM{0/23} \\
Wrists only & \NUM{28/102} & \NUM{26/102} & \textbf{\NUM{8/102}} & \NUM{43/69} & \NUM{3/69} \\
\bottomrule
\end{tabular}}
\end{table}

\begin{figure}[t]
\centering
\includegraphics[width=\linewidth]{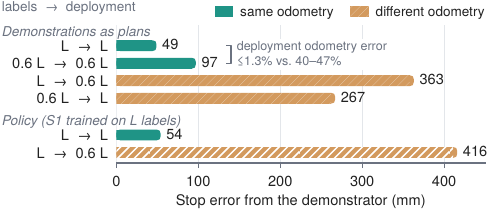}
\caption{Stop error in closed-loop simulation, \NUM{65} held-out demonstrations, medians. L: leg odometry; $0.6\,$L:
L with translation scaled by 0.6. Transition p95: \NUM{10.5}--\NUM{10.7}\,mm.}
\label{fig:consistency}
\end{figure}

\paragraph{Consistent, not accurate}
\label{sec:exp-consistency}
\artc{} needs an odometry that agrees between training and deployment rather than an accurate one: since the odometry
measures the walk both in the labels and at deployment, a consistent error cancels. To test this,
Fig.~\ref{fig:consistency} crosses the odometry of the labels with that of deployment, using the leg odometry of
\artc{} (L) and $0.6\,$L, the same odometry with its translation scaled by $0.6$. The demonstrations, replayed as
plans, can take either labels, while \SOne{} is trained on L labels.

\begin{table*}[t]
\centering
\small
\caption{\artc{} ablations in closed-loop simulation, \NUM{65} held-out demonstrations of the four tasks, same
checkpoints, delays as measured on the robot. Stop bias: signed distance past the demonstrator's final stance,
median; stop error: median magnitude. Odometry error: error of the deployment odometry along the
walk against the simulator, relative to the distance walked, median (negative: under-measured). Bottom: half of the chunks \NUM{3--10} steps late.}
\label{tab:artc}
\setlength{\tabcolsep}{3pt}
\resizebox{\linewidth}{!}{%
\begin{tabular}{llccccccc}
\toprule
 & & Stop bias & Stop err. & Odom.\ err. & Transition & Transition & Pauses & Wrist jerk \\
  Ablated & Variant & (mm) & (mm) $\downarrow$ & (\%) & p95 (mm) $\downarrow$ & ratio $\downarrow$ & (/min) $\downarrow$ & (m/s$^3$) $\downarrow$ \\
\midrule
\oursrow -- & Full \artc{} & \NUM{+2} & \NUM{54} & \NUM{-0.5} & \NUM{10.6} & \NUM{0.96} & \NUM{1.6} & \NUM{44.6} \\
\midrule
Shared odometry & Leg odometry scaled by $0.6$ at deployment & \NUM{+344} & \NUM{416} & \NUM{-41.5} & \NUM{10.7} & \NUM{0.96} & \NUM{1.6} & \NUM{58.2} \\
Shared odometry & Stance-switch increment dropped & \NUM{+21} & \NUM{56} & \NUM{-3.7} & \NUM{10.6} & \NUM{0.99} & \NUM{2.0} & \NUM{45.7} \\
Shared odometry & Simulator ground truth at deployment & \NUM{-17} & \NUM{47} & \NUM{0.0} & \NUM{10.6} & \NUM{0.98} & \NUM{1.5} & \NUM{43.5} \\
Fixed anchor & Anchor re-aligned to measured pose & \NUM{+46} & \NUM{68} & \NUM{-0.5} & \NUM{105} & \NUM{9.7} & \NUM{2.4} & \NUM{59.7} \\
Fixed anchor & Decoded in the current body frame & \NUM{-180} & \NUM{251} & \NUM{-7.3} & \NUM{475} & \NUM{37.2} & \NUM{0.7} & \NUM{214} \\
Committed prefix & No prefix & \NUM{-35} & \NUM{48} & \NUM{-1.3} & \NUM{116} & \NUM{11.1} & \NUM{1.3} & \NUM{67.6} \\
Committed prefix & Prefix not re-anchored in SE(2) & \NUM{+443} & \NUM{519} & \NUM{-30.6} & \NUM{336} & \NUM{23.7} & \NUM{1.5} & \NUM{151} \\
Synchronized transition & Keyframe-aligned entry & \NUM{+2} & \NUM{53} & \NUM{-0.6} & \NUM{12.7} & \NUM{1.19} & \NUM{1.9} & \NUM{44.5} \\
\midrule
-- & Step-wise hold instead of interpolation & \NUM{+2} & \NUM{51} & \NUM{-0.6} & \NUM{71.3} & \NUM{0.95} & \NUM{1.3} & \NUM{65.6} \\
\midrule
\grouprow \multicolumn{9}{l}{\emph{Half of the chunks late}} \\
\oursrow -- & Full \artc{} & \NUM{-4} & \NUM{57} & \NUM{-0.7} & \NUM{54.9} & \NUM{5.1} & \NUM{1.7} & \NUM{46.7} \\
Synchronized transition & Keyframe-aligned entry & \NUM{-12} & \NUM{46} & \NUM{-1.0} & \NUM{116} & \NUM{10.7} & \NUM{1.7} & \NUM{52.0} \\
\bottomrule
\end{tabular}}
\end{table*}

With a shared odometry, the robot stops \NUM{49} and \NUM{97}\,mm from the demonstrator, although the odometry error
of $0.6\,$L is \NUM{40}--\NUM{47\%} against at most \NUM{1.3\%} for L. With different odometries, it misses by \NUM{267}--\NUM{363}\,mm, even when it is
deployed with the accurate L. \SOne{} behaves the same way: it stops \NUM{54}\,mm from the demonstrator with L and
\NUM{416}\,mm with $0.6\,$L, and in the digital twin it lifts the bottle in \NUM{7} instead of \NUM{49} of \NUM{102} episodes. Transitions stay smooth in every case. What matters is thus the agreement between
the two odometries, not the accuracy of the deployed one: deploying \SOne{} with the simulator's ground truth, from which
L deviates by a median of \NUM{0.5\%}, changes the stop error only from \NUM{54} to \NUM{47}\,mm.

\paragraph{Ablations of \artc{}}
Table~\ref{tab:artc} removes one part of \artc{} at a time, with the same checkpoints, and finds the failures predicted in
Sec.~\ref{sec:artc}; see also App.~\ref{sec:exp-artc}. \emph{Shared odometry}: scaling the deployment odometry leaves every transition intact, but the robot
overshoots by \NUM{344}\,mm. \emph{Fixed anchor}: re-aligning the anchor to the pose measured at the transition looks like a
drift correction and is the most natural fix, yet it breaks the correspondence between a chunk and its observation, and the
transition jump grows tenfold, to \NUM{105}\,mm. Decoding each step in the current body frame lets the plan move with the
body; the jump reaches \NUM{475}\,mm, and the robot does not come to rest in \NUM{39} of \NUM{65} episodes, against \NUM{2}
with \artc{}. \emph{Committed prefix}: without it, the jump grows to \NUM{116}\,mm, and copying it without re-anchoring
accumulates heading error, so that the robot overshoots by \NUM{443}\,mm. \emph{Synchronized transition}: it matters once
chunks arrive late. When half of them do, entering each chunk at a keyframe doubles the jump from \NUM{55} to
\NUM{116}\,mm.

% ---------------------------------------------------------------------------------------------------------------
\subsection{Human-like motion (Q4)}
\label{sec:exp-smooth}

Table~\ref{tab:smooth} measures smoothness at three time scales. In simulation, open loop, each executor runs the
held-out demonstrations as plans, so that any difference comes from the executor, and a reference runs the same plans
without chunks. Since the plans are demonstrations by human operators, an executor that adds no roughness preserves
the human motion. On the real robot, \SOne{} with \artc{} is compared with teleoperation and with motion-capture demonstrators.

\begin{table}[t]
\centering
\small
\caption{Smoothness at three time scales. Top: simulation, open loop, same plans, wrists as commanded. Bottom: real
world, \method{} in closed loop on the runs of Table~\ref{tab:exec}. SPARC and LDLJ on 4\,s windows of the wrist speed. Medians over episodes, pauses
averaged.}
\label{tab:smooth}
\setlength{\tabcolsep}{3pt}
\resizebox{\linewidth}{!}{%
\begin{tabular}{lcccccc}
\toprule
 & \multicolumn{2}{c}{Step} & Chunk & \multicolumn{3}{c}{Movement} \\
\cmidrule(lr){2-3}\cmidrule(lr){4-4}\cmidrule(lr){5-7}
 & Joint jerk & Wrist jerk & Transition & SPARC & LDLJ & Pauses \\
 & (rad/s$^3$) $\downarrow$ & (m/s$^3$) $\downarrow$ & ratio $\downarrow$ & $\uparrow$ & $\uparrow$ & (/min) $\downarrow$ \\
\midrule
\grouprow \multicolumn{7}{l}{\emph{Simulation, open loop}} \\
Plans without chunks & -- & \NUM{245} & -- & \NUM{-2.69} & \NUM{-17.45} & \NUM{3.8} \\
Synchronous & \NUM{194} & \NUM{854} & \NUM{6.4} & \NUM{-3.55} & \NUM{-17.99} & \NUM{3.5} \\
Re-anchored RTC & \NUM{173} & \NUM{245} & \NUM{9.4} & \NUM{-2.67} & \NUM{-17.46} & \NUM{4.2} \\
\oursrow \artc{} (ours) & \NUM{72} & \NUM{245} & \NUM{0.85} & \NUM{-2.67} & \NUM{-17.46} & \NUM{3.8} \\
\midrule
\grouprow \multicolumn{7}{l}{\emph{Real world}} \\
Human, motion capture & -- & \NUM{426} & -- & \NUM{-5.36} & \NUM{-18.06} & -- \\
Human teleoperation & \NUM{544} & \NUM{621} & -- & \NUM{-3.22} & \NUM{-19.00} & \NUM{3.3} \\
\oursrow \artc{} (ours) & \NUM{373} & \NUM{155} & \NUM{0.92} & \NUM{-2.75} & \NUM{-17.05} & \NUM{1.5} \\
\bottomrule
\end{tabular}}
\end{table}

In simulation, \artc{} adds no roughness to the plans: its wrist jerk, SPARC, LDLJ and pauses equal those without
chunks, and its transitions are smoother than the motion within a chunk, with a ratio of \NUM{0.85}. Re-anchored RTC also follows
the plans within each chunk, but it shifts the whole body at every transition, with a ratio of \NUM{9.4}, and raises the joint jerk from \NUM{72} to \NUM{173}\,rad/s$^3$. Synchronous execution stops at every transition, raising wrist jerk from \NUM{245} to \NUM{854}\,m/s$^3$.

On the real robot, \method{} is smoother than human teleoperation on every metric. It lowers the wrist jerk
from \NUM{621} to \NUM{155}\,m/s$^3$ and the joint jerk from \NUM{544} to \NUM{373}\,rad/s$^3$, pauses \NUM{1.5} instead of
\NUM{3.3} times per minute, and has a higher SPARC and LDLJ. Motion capture, at \NUM{426}\,m/s$^3$, is only a reference.

The end-effector interface contributes to this smoothness and to stability, as App.~\ref{sec:exp-interface} shows. Executing
the same plans as whole-body joint targets from inverse kinematics, which chooses elbows, knees and pelvis without
knowing how a body balances while it walks, makes \NUM{8} of \NUM{93} episodes fall and raises the joint jerk by
\NUM{79\%}; with these targets, \SOne{} never lifts the bottle or opens the wardrobe door in the digital twin (Table~\ref{tab:exec-task}). Sending
only the wrists keeps the robot standing but loses the planned foot placement, and \SOne{} lifts the bottle in \NUM{28} instead of
\NUM{49} of \NUM{102} episodes. Letting \SOne{} place the hands and feet and \SZero{} move the body keeps the motion stable and smooth.

%% file: sec/5_conclusion.tex
\section{Conclusion}
\label{sec:conclusion}

We presented \method{}, a humanoid loco-manipulation system aimed at human-like WBI and built on the principle that a task is defined only where
the body interacts with the world. \SOne{}, pretrained on egocentric human video, predicts only the wrists and ankles;
\SZero{} generates human-like motion for the rest of the body; and \artc{} lets the robot predict while it moves by
executing each chunk in the frame in which it was predicted, so that localization needs to be consistent, not
accurate. On a Unitree G1, \method{} succeeds in \NUM{82.5\%} of the trials, against \NUM{47.5\%} without
egocentric pretraining, and moves more smoothly than under teleoperation.

% \section*{LLM Usage Statement}
% We used Claude (Anthropic), a large language model, for two purposes only: as a coding assistant for the
% implementation, experiments and figures, and to edit the language and grammar of all sections of the paper. It was
% not used to generate research ideas or results. The authors reviewed and verified all code and text produced with its
% assistance and take full responsibility for the content of the paper.

%% file: sec/X_suppl.tex
\clearpage
\beginappendix
App.~\ref{sec:supp-s1}, \ref{sec:supp-s0} and~\ref{sec:supp-artc} give the details of \SOne{}, \SZero{} and \artc{},
and App.~\ref{sec:supp-exp} reports additional experiments: egocentric pretraining in simulation, the tracking accuracy
of \SZero{}, ablations of \artc{}, task success with each executor, robustness to inference delay, and the interface
between the two layers.

\section{Details of \SOne{}}
\label{sec:supp-s1}

\paragraph{Action space}
The action space supports two robot hands: the hand command $h$ in Eq.~\eqref{eq:action} is one closure value per
Unitree Dex3 hand and six finger positions per BrainCo Revo2 hand, the hand used in our experiments. In pretraining, the action of each human hand is its wrist pose, the five fingertip positions in the wrist
frame and a binary closure label, all expressed in the gravity-aligned, yaw-only frame of the head camera. Human and
robot actions share one projection, and the embodiment, data source and frame are given in a structured text
prompt.

\paragraph{Training objective}
With $a^\tau=\tau a+(1-\tau)\epsilon$, $\epsilon\sim\mathcal{N}(0,I)$ and $o_n=(I_n,\ell,Z_n)$, the action head
$v_\theta$ is trained with the flow-matching objective
\begin{equation}
  \mathcal{L}(\theta)=\mathbb{E}_{\tau,\epsilon}\Bigl[\textstyle\sum_{i=0}^{H-1} w_i\,
  \bigl\|v_\theta(a^\tau,\tau,o_n)_i-(a_i-\epsilon_i)\bigr\|^2\Bigr].
  \label{eq:fm}
\end{equation}
The weights $w_i\in\{0,1\}$ mask two kinds of keyframes: keyframes beyond the end of an episode, whose
supervision would teach the policy to halt at the truncation pose, and the prefix keyframes of \artc{} described in App.~\ref{sec:supp-artc}. At inference, the flow is integrated from $\tau=0$ to $\tau=1$ in four steps.

\paragraph{Pretraining data}
\SOne{} is pretrained on Mecka~\cite{mecka}, EgoStandard~\cite{egostandard}, EgoPro~\cite{egopro}, EgoDex~\cite{egodex} and the hand data of Nymeria~\cite{nymeria}, after trajectory quality control and curation with a vision-language
model. Sources are weighted in proportion to the square root of their hours and capped at four epochs.

\paragraph{Robot teleoperation}
The operator wears a Noitom motion-capture suit; Humanoid-GPT~\cite{humanoidgpt} tracks the retargeted motion on the
G1. Each teleoperation episode records joint angles, IMU orientation, hand states, and head and wrist camera streams. The onboard
odometry of the G1 is not used for labels: it underestimates translation by a factor of $1.6$--$2.5$ on our recordings
and re-anchors its height in jumps of up to $9$\,cm. Episodes are split into training and test sets by recording, without those with frozen frames.

\paragraph{Human demonstrations}
Five demonstrators recorded about \NUM{50} hours. They wear a full-body motion-capture suit and data gloves, a chest
camera at the height of the G1 head camera, and wrist cameras placed as on the robot. PICO trackers localize the four
end effectors globally, and the gloves provide hand closure. The rigid offsets $C_e$, with $X_e=X^{\mathrm{hum}}_eC_e$,
are calibrated once to align the grasp points at the thumb web, with a residual of $0.3$--$0.5$\,cm; they are the only
robot-specific quantities in the human data. The pelvis trajectory $T_n$ comes from the leg odometry of \SZero{}
tracking the four mapped end-effector trajectories, the same odometry as for the robot data, so that $\sigma$ and the anchors are those of a robot performing the demonstration.

\paragraph{Participants}
All demonstrators and teleoperators are paid participants who were informed of the purpose of the recordings and consented to this use.

\paragraph{Fine-tuning}
Each task contributes \NUM{200} robot teleoperation episodes and \NUM{1,000} human demonstrations, so robot and
human data are mixed at 1:5. Table~\ref{tab:hparams} lists the settings of both layers.

\begin{table}[t]
\centering
\small
\caption{Training settings. \SZero{} is trained on 64 RTX 4090 GPUs; \SOne{} fine-tuning freezes the VLM.}
\label{tab:hparams}
\setlength{\tabcolsep}{3pt}
\resizebox{\linewidth}{!}{%
\begin{tabular}{lccc}
\toprule
 & \SOne{} pretraining & \SOne{} fine-tuning & \SZero{} \\
\midrule
Data & \NUM{50,000} h egocentric video & G1 teleop.\ + motion capture & \NUM{4,000} h human motion \\
Rate & \NUM{15} Hz & 50\,Hz, keyframes every 3 control steps & 50\,Hz \\
Initialization & VLM; random action head & pretrained \SOne{} & random \\
Trained parts & VLM and action head & action head (VLM frozen) & actor and critic \\
Steps & \NUM{400k} & \NUM{60k} & PPO \\
Batch & \NUM{2048} & \NUM{512} & \NUM{524,288} envs $\times$ 64 steps \\
Learning rate & $5\times10^{-5}$ & $3.4\times10^{-4}$ & $8.65\times10^{-4}$ \\
\bottomrule
\end{tabular}}
\end{table}

\section{Details of \SZero{}}
\label{sec:supp-s0}

\paragraph{Command modes}
\SZero{} is trained with eight command modes, from the pelvis alone to all \NUM{14} tracked bodies; at deployment it tracks the wrists and ankles.

\paragraph{Training data}
\SZero{} is trained from scratch on over \NUM{4,000} hours of human motion retargeted to the 29-DoF G1, including over
\NUM{2,000} in-house hours of manipulation, highly dynamic motion and motion on the ground.

\paragraph{Deployment}
The targets are given at the future control steps $\Delta=\{0,1,2,3,4,25\}$. The wrist compensation of Sec.~\ref{sec:s0} is a
task-space proportional-integral term on the pose error $e$ of each wrist: the integral of $k_I e$, with
$k_I=2\,\mathrm{s}^{-1}$ and bounded to 8\,cm and 0.35\,rad, plus $k_P e$ with $k_P=0.3$, is mapped to the seven arm
joints by a damped least-squares inverse of the wrist Jacobian with damping 0.05\,m and added to their PD targets. The
output of \SZero{} is unchanged.

\section{Details of \artc{}}
\label{sec:supp-artc}

\paragraph{Execution}
At every control step, the executor advances a dense index $j$ in the current chunk $k$ and reads the interpolated
action $r^k(j)$, which equals $a^k_i$ at $j=is$ and is linear in between. \SZero{} receives the targets
$X^\star_{n+\delta}=A_k\cdot r^k(j+\delta)$, $\delta\in\Delta$, together with $T_n$, as in Sec.~\ref{sec:s0}. Linear
interpolation is necessary: a step-wise hold gives a $50/s\approx17$\,Hz staircase.

\paragraph{Leg odometry}
The same code produces the training labels and, at deployment, the state history, the anchors and the pelvis pose
given to \SZero{}. The horizontal position is left unfiltered, since a low-pass filter would make the
stance foot slide in $\mathcal{W}$. Workhorse~\cite{workhorse}, by contrast, locates its training poses with external
base stations and deploys with a Kalman-filter estimate, a gap that its drift augmentation must bridge.

\paragraph{No global accuracy needed}
Roll and pitch come from the IMU and the height from the stance foot, so the error accumulates only in the heading
and the horizontal position. Let the odometry return $\hat T_n=E_nT_n$, where $T_n$ is the true pelvis pose and
$E_n\in SE(2)$ the accumulated planar
drift. Every quantity that \SOne{} observes or produces is a relative pose between two frames measured by this
odometry: the state history of Sec.~\ref{sec:s1}, the labels of Eq.~\eqref{eq:labels}, the prefix of Eq.~\eqref{eq:prefix} and
the targets, which \SZero{} receives relative to the pelvis as in Sec.~\ref{sec:s0}.

\begin{proposition}
\label{prop:consistency}
If the training labels and deployment use the same odometry, and every chunk is decoded in the frame in which it was
predicted, the accumulated drift cancels from all of these quantities. What remains is the relative drift
$E_{n'}^{-1}E_n$ over at most one chunk, from the same estimator in both.
\end{proposition}

\noindent\emph{Proof.} Since $E_n$ is planar, $\nu(\hat T_n)=E_n\,\nu(T_n)$, so every anchor carries the drift of
its control step, $\hat A=E_{n_0}A$ and $\hat A_k=E_{n_k}A_k$. Substituting gives
\begin{equation}
  \begin{aligned}
    \nu(\hat T_n)^{-1}\hat T_nK_e&=\nu(T_n)^{-1}T_nK_e,\\
    \hat A^{-1}\hat T_{n_0+is}&=A^{-1}\,E_{n_0}^{-1}E_{n_0+is}\,T_{n_0+is},\\
    \hat A_{k+1}^{-1}\hat A_k&=A_{k+1}^{-1}\,E_{n_{k+1}}^{-1}E_{n_k}\,A_k,\\
    \hat T_n^{-1}\hat A_k\cdot a&=T_n^{-1}\,E_n^{-1}E_{n_k}\,A_k\cdot a.
  \end{aligned}
  \label{eq:proof}
\end{equation}
The accumulated drift cancels in each case. The remaining relative drift spans at most one chunk, and with shared
odometry it is produced by the same integrator in the labels and at deployment. If a chunk were decoded in a frame
other than $A_k$, Eq.~\eqref{eq:proof} would contain the drift between that frame and $A_k$, which training never
shows. \hfill$\square$

The systematic part of the remaining drift, such as a scale error of the odometry, is thus part of what \SOne{} has
learned, not an error it must tolerate. Accurate localization, $E_n=I$, is sufficient but not necessary, and using different estimators for the labels and the deployment
prevents the cancellation even when the deployed estimator is more accurate.

\paragraph{Committed prefix}
When chunk $k{+}1$ is observed, chunk $k$ has reached the dense index $u$, so that $i_0=\lfloor u/s\rfloor$ in
Eq.~\eqref{eq:prefix}. The prefix includes the pelvis poses $\sigma$ and is fixed as the first $P$ keyframes of chunk
$k{+}1$, with $P=5$ at deployment. In each training chunk, the first $m\sim\mathcal{U}\{0,\dots,\lfloor 0.3H\rfloor\}$ keyframes are given as clean ground
truth, with flow time $\tau=1$ and $w_i=0$ in Eq.~\eqref{eq:fm}, and $m=0$ with probability $0.25$, so that the same
policy also runs without a prefix. At inference, the prefix overwrites the first $P$ keyframes of the sample before the
first integration step and after every step. This follows training-time RTC~\cite{rtc_training}; unlike the soft guidance of~\cite{rtc}, this hard constraint matches the
training objective and keeps the integration on the committed keyframes.

\paragraph{Transition timing}
Chunk $k{+}1$ takes over at the first control step $n$ with $n-n_{k+1}\ge d\,s$, or earlier if chunk $k$ runs out, and it
starts at the dense index
\begin{equation}
  j_0=\min\bigl(\max\bigl(d\,s,\; n-n_{k+1}+(u \bmod s)\bigr),\;(P-1)\,s\bigr).
  \label{eq:entry}
\end{equation}
The middle term is the point that chunk $k$ reaches at control step $n$, in the indexing of chunk $k{+}1$: chunk $k{+}1$
starts at the last keyframe before $u$, which lies $u\bmod s$ control steps behind where chunk $k$ was at the observation,
and $n-n_{k+1}$ control steps have passed since. Starting there skips the points of chunk $k{+}1$ that already lie in the
past, so that no motion is repeated or lost, and the upper bound keeps the entry within the committed prefix.

A new chunk is requested so that each chunk executes for about $T_{\text{exec}}=40$ control steps. \SOne{} runs on an NVIDIA
RTX 5090 with a median latency of \NUM{80}\,ms per chunk, and a chunk reaches the robot \NUM{139}\,ms after its
observation; rounded up to whole keyframes, this gives the delay $d=3$. Table~\ref{tab:latency} lists the measured
timing, and Algorithm~\ref{alg:artc} summarizes the executor.

\begin{table}[t]
\centering
\small
\caption{Timing of \artc{} on the robot, over all real runs: \NUM{13,762} chunks, of which \NUM{13,348} were executed.}
\label{tab:latency}
\setlength{\tabcolsep}{4pt}
\begin{tabular}{lcc}
\toprule
 & p50 & p95 \\
\midrule
Image request to observation (ms) & \NUM{24} & \NUM{25} \\
\SOne{} inference (ms) & \NUM{80} & \NUM{147} \\
Observation to chunk arrival (ms) & \NUM{139} & \NUM{159} \\
Chunk period (control steps) & \NUM{40} & \NUM{40} \\
\midrule
Chunks arriving late (\%) & \multicolumn{2}{c}{\NUM{4.3}} \\
\SZero{} step, observation to PD target (ms) & \NUM{3.7} & \NUM{4.5} \\
\bottomrule
\end{tabular}
\end{table}

\begin{algorithm}[t]
\caption{\artc{} (producer on the workstation, consumer at 50\,Hz)}
\label{alg:artc}
\begin{algorithmic}[1]
\Statex \textbf{Producer}, triggered once the current chunk has executed $T_{\text{exec}}-d\,s$ control steps
\State $n_{k+1}\gets n$;\; $A_{k+1}\gets \nu(T_n)$;\; $u\gets$ dense index reached in chunk $k$
\State $\tilde a^{k+1}_{0:P}\gets (A_{k+1}^{-1}A_k)\cdot a^k_{\lfloor u/s\rfloor:\lfloor u/s\rfloor+P}$ \Comment{Eq.~\eqref{eq:prefix}}
\State $a^{k+1}_{0:H}\gets$ \SOne{}$(o_{n_{k+1}})$ with prefix $\tilde a^{k+1}_{0:P}$ \Comment{hard-pinned}
\State send $(a^{k+1}, A_{k+1}, u, d)$ to the consumer
\Statex \textbf{Consumer}, every control step $n$
\State $T_n\gets$ leg odometry(IMU, joints) \Comment{shared odometry}
\If{a pending chunk has waited $\ge d\,s$ control steps \textbf{or} the current chunk is exhausted}
  \State switch to it; set the dense index to $j_0$ \Comment{Eq.~\eqref{eq:entry}, synchronized transition}
\EndIf
\State $X^\star_{n+\delta}\gets A_k\cdot r^k(j+\delta)$ for $\delta\in\Delta$ \Comment{fixed anchor}
\State $q^\star_n\gets$ \SZero{}$(T_n^{-1}X^\star)$ \Comment{Sec.~\ref{sec:s0}};\; $j\gets j+1$
\end{algorithmic}
\end{algorithm}

\section{Additional experiments}
\label{sec:supp-exp}

All simulated episodes come from recording sessions that no fine-tuning run has seen. The smoothness comparison of
Sec.~\ref{sec:exp-smooth} and the ablations of Table~\ref{tab:artc} use all \NUM{65} held-out episodes of the four
tasks. The interface ablation of App.~\ref{sec:exp-interface} and the policy under delay of App.~\ref{sec:exp-delay} use
\NUM{93} episodes, \NUM{44} of these \NUM{65} and \NUM{49} held-out walks to the objects of the tasks; the delayed plans
of App.~\ref{sec:exp-delay} are the \NUM{44} task episodes. App.~\ref{sec:exp-s0} tests \SZero{} on
\NUM{82} held-out motions, and the digital twin of App.~\ref{sec:exp-ego-sim} starts from the poses of real deployments.
Joint jerk is measured over the arm joints, except for \SZero{}, where it covers all 29 joints. Wrist jerk is that of
the executed wrists relative to the pelvis, except in the open-loop block of Table~\ref{tab:smooth}, which scores the
commanded wrists.

% ---------------------------------------------------------------------------------------------------------------
\subsection{Egocentric pretraining in simulation}
\label{sec:exp-ego-sim}

To separate the effect of egocentric pretraining from that of the robot data, we fine-tune \SOne{} twice on the same
\NUM{886} robot demonstrations of an earlier, smaller collection, which covers the four tasks and a tray task, for \NUM{20}k steps instead of the \NUM{60}k of Table~\ref{tab:hparams}, once from a randomly initialized action head and once after
egocentric pretraining, and run both in closed loop with \artc{} and \SZero{} in a digital twin of the room in
which the real tasks are performed. The head camera image is rendered from a Gaussian-splat reconstruction of the room
built from the robot's own head-camera frames; physics, the task objects and the remaining views come from MuJoCo.
Every episode starts from the pose of a real deployment of the task: \NUM{34} starts for Rubbish, \NUM{23} for
Wardrobe, and \NUM{12} for Curtain, the latter with two policy seeds. Stages are read from the simulator state.

% ---------------------------------------------------------------------------------------------------------------
\subsection{Tracking accuracy of \SZero{}}
\label{sec:exp-s0}

We compare \SZero{} with the released ScaleBFM checkpoint~\cite{scalebfm} in two settings. On the official ScaleBFM
test sets of Table~\ref{tab:s0-bench}, every motion is tracked in each of the eight command modes, and differences are
tested with a paired bootstrap over motions. For Table~\ref{tab:s0}, on \NUM{82} held-out G1 demonstrations of teleoperation and human motion capture that neither tracker saw in training, the action labels are replayed in closed-loop
simulation as at deployment: in the four-body mode, with the deployment future offsets, with chunks taking over
$d\,s=9$ control steps after their observation, and with the wrist compensation on. Errors compare executed with commanded end effectors.

\begin{table}[t]
\centering
\small
\caption{Official ScaleBFM test sets, \NUM{93,184} motion--mode pairs over eight command modes. Errors as defined by
ScaleBFM; joint position: L2 norm over the 29 joint angles; bold: significant (paired bootstrap, 95\%).}
\label{tab:s0-bench}
\setlength{\tabcolsep}{3pt}
\resizebox{\linewidth}{!}{%
\begin{tabular}{lcccccc}
\toprule
 & Success & \multicolumn{2}{c}{Body pos.\ (mm) $\downarrow$} & Body rot. & Joint pos. & Root rot. \\
\cmidrule(lr){3-4}
Tracker & (\%) $\uparrow$ & global & relative & (rad) $\downarrow$ & (rad) $\downarrow$ & (rad) $\downarrow$ \\
\midrule
ScaleBFM (released) & \NUM{99.41} & \NUM{78.3} & \NUM{49.5} & \NUM{0.199} & \NUM{0.884} & \NUM{0.129} \\
\oursrow \SZero{} (ours) & \textbf{\NUM{99.49}} & \textbf{\NUM{77.1}} & \textbf{\NUM{45.9}} & \textbf{\NUM{0.185}} & \textbf{\NUM{0.790}} & \textbf{\NUM{0.119}} \\
\bottomrule
\end{tabular}}
\end{table}

\begin{table}[t]
\centering
\small
\caption{End-effector tracking on \NUM{82} held-out G1 demonstrations in simulation, four-body mode, wrist
compensation on. Error over the four end effectors, mean and 95th percentile over control steps; joint jerk of the executed
motion over the 29 joints.}
\label{tab:s0}
\setlength{\tabcolsep}{3pt}
\resizebox{\linewidth}{!}{%
\begin{tabular}{lccccc}
\toprule
 & & End eff. & End eff. & End eff. & Joint jerk \\
Tracker & Stable & (mm) $\downarrow$ & ($^\circ$) $\downarrow$ & p95 (mm) $\downarrow$ & (rad/s$^3$) $\downarrow$ \\
\midrule
ScaleBFM (released) & \NUM{82/82} & \NUM{54.4} & \NUM{8.98} & \NUM{108.2} & \NUM{367} \\
\oursrow \SZero{} (ours) & \NUM{82/82} & \textbf{\NUM{46.3}} & \textbf{\NUM{6.39}} & \textbf{\NUM{90.4}} & \textbf{\NUM{349}} \\
\bottomrule
\end{tabular}}
\end{table}

On the official test sets, \SZero{} improves every metric significantly. On the held-out demonstrations, it reduces
the end-effector error by \NUM{8.1}\,mm and \NUM{2.6}$^\circ$, or \NUM{9.4} and \NUM{8.7} standard errors, its 95th percentile by \NUM{17.8}\,mm, and the joint jerk by \NUM{5\%}.

% ---------------------------------------------------------------------------------------------------------------
\subsection{Ablations of \artc{}}
\label{sec:exp-artc}

Each ablation removes one part of \artc{} at deployment, namely shared odometry, fixed anchors, the committed prefix
or the synchronized transition, with the same \SOne{} checkpoint and the same \SZero{}. None requires retraining, since
\SOne{} is trained without a prefix in 25\% of the samples and therefore also runs without one. The ablations use the
closed-loop simulation of Sec.~\ref{sec:exp-setup} on the \NUM{65} held-out demonstrations, with delays drawn from the robot measurements of Table~\ref{tab:latency}. We report where the robot stops relative to the demonstrator's
final stance, which measures the walk directly. The following adds to the results of Table~\ref{tab:artc}. The robot does not fall in any of the \NUM{780} episodes of the twelve variants.

\emph{Fixed anchor.} With the anchor re-aligned at each transition, pauses rise from \NUM{1.6} to \NUM{2.4} per minute, and
the robot fails to come to rest after its approach in \NUM{6} of \NUM{65} episodes instead of \NUM{2}. Decoding in the
current body frame raises the wrist jerk almost fivefold.

\emph{Committed prefix.} Without re-anchoring, the heading error grows to \NUM{52}$^\circ$ against \NUM{19}$^\circ$.

\emph{Synchronized transition.} With the measured delays, few chunks are late, and a keyframe-aligned entry raises
the transition ratio only to \NUM{1.19}. When half of the chunks are late, its jump is larger than that of \artc{} in \NUM{60} of \NUM{65} episodes.

\emph{Shared odometry.} With the deployment odometry scaled by $0.6$, the robot overshoots by more than \NUM{100}\,mm in every episode. A subtler mismatch has the same effect.
The leg odometry adds the horizontal displacement of the stance foot at every control step, including the control step at which the
stance switches to the other foot; dropping this stance-switch increment makes the odometry under-measure the walk by
\NUM{3.7\%} instead of \NUM{0.5\%}, and the robot overshoots by a median of \NUM{19}\,mm over paired episodes. Since the
leg odometry deviates from the ground truth by a median of only \NUM{0.5\%} in simulation, localizing with the ground truth moves the median
stop by only \NUM{-6}\,mm per episode. Fig.~\ref{fig:consistency} tests consistency directly, and consistency also
decides the task: in the digital twin, over the three runs of Table~\ref{tab:exec-task}, the policy lifts the bottle in \NUM{7} of \NUM{102} episodes with the scaled odometry, \NUM{49} with the shared one and \NUM{42} with ground truth.

\emph{Interpolation.} Holding keyframes instead of interpolating them raises joint jerk from \NUM{81} to
\NUM{238}\,rad/s$^3$.

% ---------------------------------------------------------------------------------------------------------------
\subsection{Task success with each executor}
\label{sec:exp-exec-task}

For Table~\ref{tab:exec-task}, we run egocentrically
pretrained \SOne{} policies, fine-tuned on the robot demonstrations of App.~\ref{sec:exp-ego-sim}, in the digital twin
with the task objects and change only the executor. Episodes start from the poses of the \NUM{34} real rubbish and \NUM{23} real wardrobe deployments. Three runs, the pretrained checkpoint of App.~\ref{sec:exp-ego-sim} with one policy
seed and a second pretrained checkpoint with two, give the \NUM{102} rubbish and \NUM{69} wardrobe episodes per executor.

\artc{} lifts the bottle most often in each run, in \NUM{15}, \NUM{16} and \NUM{18} of \NUM{34} episodes against at most
\NUM{8}, \NUM{14} and \NUM{15} with the other executors.

% ---------------------------------------------------------------------------------------------------------------
\subsection{Robustness to inference delay}
\label{sec:exp-delay}

A slower policy delivers its chunks later. By Eq.~\eqref{eq:entry}, \artc{} enters each chunk at the point that
corresponds to the elapsed time in the frame of its observation, so the delay does not change where the motion
continues, as long as the entry stays within the committed prefix. Table~\ref{tab:delay} tests this in simulation with
every chunk delivered with a fixed delay, first for the executor alone and then for the policy.

\emph{Execution.} The plans are the demonstrations of the \NUM{44} held-out manipulation episodes, streamed as chunks.
Since every chunk is cut from the same continuous stream, consecutive chunks agree beyond the prefix, and the entry is
not bounded by $P$. With chunks delivered \NUM{200}--\NUM{560}\,ms after their observation, the transition jump of
\artc{} stays at that of an ordinary keyframe at every delay. Re-anchoring each arriving chunk to the measured pose, in
contrast, turns the motion of the body during the delay into a jump that grows with it, to \NUM{359}\,mm, \NUM{33}
times an ordinary keyframe, at \NUM{560}\,ms. The walk degrades accordingly: the stop error of re-anchored RTC grows
from \NUM{29} to \NUM{763}\,mm, and \NUM{2} of the \NUM{44} episodes fall at \NUM{560}\,ms, whereas \artc{} stops within
\NUM{50}--\NUM{63}\,mm of the demonstrator at every delay and never falls.

\emph{Policy.} With \SOne{} on the \NUM{93} held-out episodes, each new chunk of \artc{} begins with keyframes copied
from the current one. As long as the delay ends within them, the transition enters within the copied keyframes and the
command continues unchanged. The transition jump is therefore \NUM{11}\,mm at \NUM{200}\,ms, where the entry falls on a
keyframe, and zero at \NUM{240} and \NUM{300}\,ms, the longest delays covered by $P=5$ and by $P=6$, the longest prefix
\SOne{} is trained with. Re-anchored RTC jumps by \NUM{103}--\NUM{153}\,mm, doubles the joint jerk, and stops
\NUM{44}--\NUM{83}\,mm from the demonstrator, against \NUM{35}--\NUM{38}\,mm for \artc{}. The prefix length thus sets
the delay that \artc{} absorbs exactly, and the walk stays accurate beyond it: with $P=5$ and chunks delivered
\NUM{320}--\NUM{560}\,ms late, \artc{} stops \NUM{33}--\NUM{41}\,mm from the demonstrator, against
\NUM{78}--\NUM{119}\,mm for re-anchored RTC. On the robot, chunks arrive after \NUM{139}\,ms, well within $P=5$.

\emph{Task.} In the digital twin, the three runs of Table~\ref{tab:exec-task} keep their ranking when chunks are
delivered at \NUM{240}\,ms with $P=5$ instead of the robot's delay. \artc{} lifts the bottle in \NUM{46} of \NUM{102}
rubbish episodes, re-anchored RTC in \NUM{27} and asynchronous execution in \NUM{24}, close to the \NUM{49}, \NUM{30} and \NUM{27} at the robot's delay, and \artc{} leads in each run. At \NUM{300}\,ms with $P=6$, \artc{} lifts the bottle in \NUM{45}
episodes, against \NUM{34} and \NUM{33}, and drops it into the bin in \NUM{11}, against \NUM{1} and \NUM{0}.

\begin{table}[t]
\centering
\small
\caption{Inference delay in simulation, every chunk delivered with a fixed delay. Top: the plans of \NUM{44}
held-out manipulation demonstrations, open loop. Bottom: \SOne{} in closed loop on \NUM{93} held-out demonstrations, with the delay covered by
the committed prefix of $P$ keyframes. R: re-anchored RTC; A: \artc{}. Medians over episodes. Transition 0: the entry falls inside the prefix, so the command continues exactly.}
\label{tab:delay}
\setlength{\tabcolsep}{3pt}
\resizebox{\linewidth}{!}{%
\begin{tabular}{lccOcOcOc}
\toprule
 & & \multicolumn{2}{c}{Transition p95 (mm) $\downarrow$} & \multicolumn{2}{c}{Transition ratio $\downarrow$} & \multicolumn{2}{c}{Joint jerk (rad/s$^3$) $\downarrow$} & Stop err.\ (mm) $\downarrow$ \\
\cmidrule(lr){3-4}\cmidrule(lr){5-6}\cmidrule(lr){7-8}\cmidrule(lr){9-9}
Delay (ms) & $P$ & R & A & R & A & R & A & R / A \\
\midrule
\grouprow \multicolumn{9}{l}{\emph{Demonstrations as plans}} \\
\NUM{200} & -- & \NUM{105} & \textbf{\NUM{10.5}} & \NUM{9.4} & \textbf{\NUM{0.89}} & \NUM{167} & \textbf{\NUM{69}} & \textbf{\NUM{29}} / \NUM{50} \\
\NUM{320} & -- & \NUM{170} & \textbf{\NUM{10.6}} & \NUM{14.7} & \textbf{\NUM{0.91}} & \NUM{262} & \textbf{\NUM{71}} & \textbf{\NUM{34}} / \NUM{51} \\
\NUM{440} & -- & \NUM{243} & \textbf{\NUM{10.7}} & \NUM{20.8} & \textbf{\NUM{0.93}} & \NUM{387} & \textbf{\NUM{93}} & \NUM{88} / \textbf{\NUM{51}} \\
\NUM{560} & -- & \NUM{359} & \textbf{\NUM{10.4}} & \NUM{33.5} & \textbf{\NUM{0.87}} & \NUM{612} & \textbf{\NUM{156}} & \NUM{763} / \textbf{\NUM{63}} \\
\midrule
\grouprow \multicolumn{9}{l}{\emph{Policy (\SOne{})}} \\
\NUM{200} & 5 & \NUM{103} & \textbf{\NUM{11.3}} & \NUM{7.8} & \textbf{\NUM{0.87}} & \NUM{192} & \textbf{\NUM{98}} & \NUM{44} / \textbf{\NUM{35}} \\
\NUM{240} & 5 & \NUM{123} & \textbf{\NUM{0}} & \NUM{9.7} & \textbf{\NUM{0}} & \NUM{212} & \textbf{\NUM{102}} & \NUM{55} / \textbf{\NUM{35}} \\
\NUM{300} & 6 & \NUM{153} & \textbf{\NUM{0}} & \NUM{11.3} & \textbf{\NUM{0}} & \NUM{243} & \textbf{\NUM{103}} & \NUM{83} / \textbf{\NUM{38}} \\
\bottomrule
\end{tabular}}
\end{table}

% ---------------------------------------------------------------------------------------------------------------
\subsection{Interface ablation}
\label{sec:exp-interface}

We execute the same plans through three interfaces between \SOne{} and \SZero{}, keeping \artc{} and everything else
fixed. The plans are the teleoperation demonstrations of \NUM{93} held-out episodes, the four tasks and their approach
walks, replayed open loop as action chunks as in Sec.~\ref{sec:exp-smooth}, to isolate the interface.
\begin{itemize}
  \item \emph{Wrists + ankles} (ours): the four end-effector poses, tracked by \SZero{} in its four-body mode.
  \item \emph{Joint command}: a damped least-squares inverse-kinematics solver over the floating base and 29
        joints, warm-started from the measured pose, converts the four targets of each future frame into a
        whole-body configuration, whose bodies \SZero{} tracks in its full-body mode. The IK, not the tracker, decides
        elbows, knees and pelvis.
  \item \emph{Wrists only}: only the wrist poses reach \SZero{}, which places the feet itself.
\end{itemize}

\begin{table}[t]
\centering
\small
\caption{Interface ablation in simulation, open loop, the same plans of \NUM{93} held-out demonstrations executed
with \artc{}, without the wrist compensation of Sec.~\ref{sec:s0}. Stable: episodes without a fall. Tracking: error of the measured wrists against the commanded targets,
relative to the pelvis. Stop: distance from the demonstrator's final stance. Slip: horizontal motion of the
supporting foot per meter walked. Medians over episodes.}
\label{tab:interface}
\setlength{\tabcolsep}{3pt}
\resizebox{\linewidth}{!}{%
\begin{tabular}{llcccccc}
\toprule
 & & & Tracking & Stop & Slip & Joint jerk & Wrist jerk \\
Interface & \SZero{} mode & Stable & (mm) $\downarrow$ & (mm) $\downarrow$ & (mm/m) $\downarrow$ & (rad/s$^3$) $\downarrow$ & (m/s$^3$) $\downarrow$ \\
\midrule
\oursrow Wrists + ankles (ours) & 4 bodies & \textbf{\NUM{93/93}} & \textbf{\NUM{39}} & \textbf{\NUM{48}} & \textbf{\NUM{57}} & \textbf{\NUM{103}} & \textbf{\NUM{62}} \\
Joint command (IK) & full body & \NUM{85/93} & \NUM{112} & \NUM{88} & \NUM{149} & \NUM{184} & \NUM{115} \\
Wrists only & wrists & \textbf{\NUM{93/93}} & \NUM{60} & \NUM{65} & \NUM{87} & \NUM{116} & \NUM{72} \\
\bottomrule
\end{tabular}}
\end{table}

Executing the plans as whole-body joint targets costs what the interface is meant to keep. The IK chooses elbows,
knees and pelvis without knowing how a body balances while it walks, so the tracker follows a configuration it cannot
always realize: \NUM{8} of the \NUM{93} episodes fall, the wrists miss their targets by \NUM{112} instead of
\NUM{39}\,mm, the supporting foot slips \NUM{2.6} times as far and joint jerk rises by \NUM{79\%} in the arms and \NUM{55\%} in the legs. Leaving the feet to
the tracker keeps the robot standing but loses the planned foot placement: the stop error grows from \NUM{48} to \NUM{65}\,mm, with \NUM{21\%} of the episodes beyond \NUM{100}\,mm against \NUM{6\%}, and the wrists, carried by a pelvis the plan did not
choose, miss by \NUM{60}\,mm. Only the four end effectors let \SZero{} realize the plan at the hands and the feet while it keeps
the balance and the human-like coordination of the rest of the body.

The same holds when \SOne{} itself drives the robot to the task objects. Table~\ref{tab:exec-task} runs the same checkpoints and seeds through each interface in the digital twin. Through the joint command, the robot walks farther, with a median displacement of \NUM{0.68} against \NUM{0.56}\,m at the rubbish, and never touches the bottle or opens the door; as it never succeeded, it was run once. With wrists
only, the policy lifts the bottle in \NUM{28} of \NUM{102} episodes against \NUM{49}, and fewer in each run.